\documentclass[conference]{IEEEtran}
\usepackage{tikz}

\usepackage{url} 
\usepackage{cite}
\usepackage[numbers]{natbib}
\usepackage{amsmath,amssymb,amsfonts}
\usepackage{booktabs,tabularx,array}
\usepackage{algorithmic}
\usepackage{graphicx}
\usepackage{textcomp}
\usepackage{booktabs}
\usepackage{xcolor}
\usepackage{soul}
\usetikzlibrary{positioning,arrows.meta,shapes.geometric,calc,fit,backgrounds}
\definecolor{nlfill}{HTML}{FDECEC}\definecolor{nldraw}{HTML}{B3261E}
\definecolor{flfill}{HTML}{EAF0FB}\definecolor{fldraw}{HTML}{1F4E9E}
\definecolor{xedge}{HTML}{C2185B}
\definecolor{okgreen}{HTML}{2E7D32}\definecolor{nored}{HTML}{C62828}
\definecolor{gbmfill}{HTML}{E8F5E9}\definecolor{gbmdraw}{HTML}{4E8F52}
\definecolor{decfill}{HTML}{FFF6D6}\definecolor{decdraw}{HTML}{B8941F}
\definecolor{edgefill}{HTML}{F3E8F7}\definecolor{edgedraw}{HTML}{7B4E8C}
\definecolor{llmfill}{HTML}{FFEBD6}\definecolor{llmdraw}{HTML}{C9762B}
\definecolor{stopfill}{HTML}{F2F2F2}\definecolor{stopdraw}{HTML}{8A8A8A}
\tikzset{
  kgbox/.style={rectangle, rounded corners=2pt, line width=0.6pt, inner sep=3pt, align=left},
  fl/.style={kgbox, draw=fldraw, fill=flfill, font=\ttfamily\fontsize{6.6}{8.3}\selectfont},
  nl/.style={kgbox, draw=nldraw, fill=nlfill},
  xe/.style={-{Stealth[length=4pt,width=3.5pt]}, line width=0.8pt, draw=xedge},
  xelab/.style={font=\scriptsize\itshape, text=xedge, fill=white, inner sep=1pt},
  tag/.style={font=\tiny\sffamily\bfseries, inner sep=1.5pt, rounded corners=1pt, text=white},
}
\newcommand{\leanname}[2]{{\color{fldraw!75}\fontsize{5.4}{8.3}\selectfont #1}\\{\fontsize{7.2}{8.3}\selectfont\bfseries #2}}
\newcommand{\leancode}[1]{#1}

\usepackage{listings}
\usepackage{float}

\makeatletter
\newcommand{\linebreakand}{%
  \end{@IEEEauthorhalign}
  \hfill\mbox{}\par
  \mbox{}\hfill\begin{@IEEEauthorhalign}
}
\makeatother

\def\BibTeX{{\rm B\kern-.05em{\sc i\kern-.025em b}\kern-.08em
    T\kern-.1667em\lower.7ex\hbox{E}\kern-.125emX}}
\newcommand{\coderepo}{\url{https://github.com/ryan-divan/expmath-kg}}
\begin{document}

\title{
{Bipartite Edge Recovery in Formalized Mathematics}\\
\thanks{This work was supported by the DARPA Exponentiating Mathematics program under contract DOD HR001126CE054.}
}

\author{\IEEEauthorblockN{Bockman Cheung}
\IEEEauthorblockA{\textit{Department of Mathematics} \\
\textit{University of California, Los Angeles}\\
Los Angeles, USA \\
bmcheung@ucla.edu}
\and
\IEEEauthorblockN{Ryan Divan}
\IEEEauthorblockA{\textit{Department of Mathematics} \\
\textit{Princeton University}\\
Princeton, USA \\
rd2700@princeton.edu}
\and
\IEEEauthorblockN{Eli Perman}
\IEEEauthorblockA{\textit{Department of Mathematics} \\
\textit{University of California, Los Angeles}\\
Los Angeles, USA \\
elperman@ucla.edu}
\linebreakand
\IEEEauthorblockN{Justin M. Baker}
\IEEEauthorblockA{\textit{Department of Mathematics} \\
\textit{University of California, Los Angeles}\\
Los Angeles, USA \\
justin@math.ucla.edu}
\and
\IEEEauthorblockN{Matthew Sottile}
\IEEEauthorblockA{\textit{Center for Applied Scientific Computing} \\
\textit{Lawrence Livermore National Laboratory}\\
Livermore, USA \\
sottile2@llnl.gov}
\and
\IEEEauthorblockN{Andrea L. Bertozzi}
\IEEEauthorblockA{\textit{Department of Mathematics} \\
\textit{University of California, Los Angeles}\\
Los Angeles, USA \\
bertozzi@ucla.edu}
}
\maketitle

\begin{abstract}
Several major recent breakthroughs in mathematics were enabled by machine-driven, large-scale autoformalization of mathematics, with the translation of whole papers and textbooks into machine-checked libraries.
However, there remains an open problem of verifying that the two representations, a natural-language (NL) source and a formal-language (FL) library, are equivalent.
We model the pairing as a bipartite knowledge graph (KG) whose cross-edges, labeled \emph{formalizes}, link NL statement(s) to the corresponding FL declaration(s).
We study the recovery and generation of these cross-edges as a link-prediction problem.
Recovery predicts human-labeled cross-edges between existing NL-FL corpora; generation is autoformalization of NL that produces these cross-edges together with the formal declarations.
These problems are particularly challenging as they may be sparse and many-to-many: a statement may be split into several declarations, a declaration may serve several statements, and many vertices may have no counterpart.
We leverage community-developed projects with labeled \LaTeX{} (NL) and Lean (FL) cross-edges to train a model combining gradient-boosted edge scores, a global assignment that may leave a statement unmatched, and deferral of uncertain edges to an LLM.
Across six projects, our hybrid pipeline improves edge precision and $F_1$ over an LLM-only baseline at less than half of its API cost, and it transfers to improved formalization of research mathematics.
\end{abstract}



\section{Introduction}
{
Verification of the correspondence between natural language (NL) and formal language (FL) is critical for large scale mathematical formalization efforts~\cite{rammal2026formalizingmathematicsscale, kung2026leapsuperchargingllmsformal, xin2024deepseek}.
In formal mathematics, a proof assistant can certify that a theorem follows from explicit assumptions, but not that the theorem faithfully expresses the natural-language claim that motivated it.
This raises three questions: 1) \emph{formal correctness}, whether a proof checks; 2) \emph{correspondence}, whether it proves the stated claim; and 3) \emph{scientific adequacy}, whether that claim addresses the question of interest. This paper focuses on the problem of determining correspondence.
Correspondence provides an audit and retrieval layer between the two representations that can expose unsupported claims \cite{ji2023survey}, support finer-grained feedback for autoformalization \cite{guo2025deepseek, jiang2022draft, yang2023leandojo}, and connect existing mathematical corpora to formal libraries.
Formalized mathematics is a useful testbed: the formal layer is machine-checkable, and several community projects record their NL--FL correspondences with \texttt{leanblueprint}~\cite{massot2020leanblueprint}; we call such an author-recorded set of cross-edges a \emph{blueprint}.}

\begin{figure}[!ht]
    \centering
\includegraphics[width=1.0\linewidth,keepaspectratio]{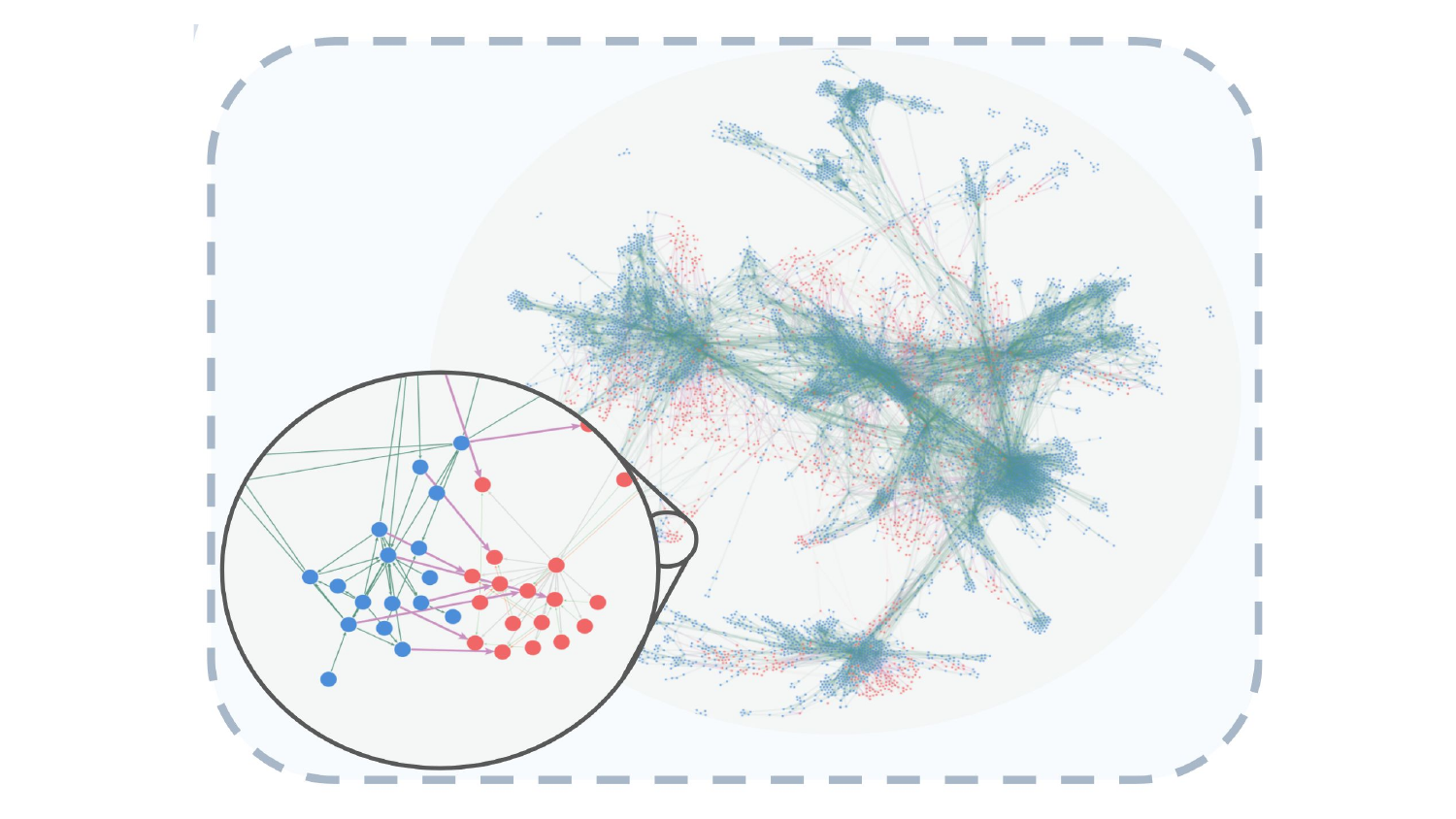}
    \caption{{A bipartite KG for the \texttt{ErgodicTheory} project~\cite{erdogictheory}.} Blue nodes represent formal-language (FL) declarations with dependency edges in green; red nodes represent natural-language (NL) statements with document relations in grey; pink edges represent the bipartite NL--FL correspondence relation.}
    \label{erdogictheory}
\end{figure}

{Let $G_{\mathrm{NL}}=(V_{\mathrm{NL}},E_{\mathrm{NL}})$ and $G_{\mathrm{FL}}=(V_{\mathrm{FL}},E_{\mathrm{FL}})$ be graphs extracted from a natural-language source and a formal-language source. The vertices of $G_{\mathrm{NL}}$ are the labeled statements of the source (axioms, definitions, lemmas, theorems), the vertices of $G_{\mathrm{FL}}$ are Lean declarations, and the edges within each layer record dependencies between them. Correspondence between two terms is relational and therefore naturally represented by a bipartite knowledge graph (KG). A cross-edge joins an NL statement to an FL declaration that \emph{formalizes} it. }

\begin{figure}[!ht]
      \centering
      \begin{tikzpicture}[node distance=5mm and 2.5mm]
\node[fl, text width=0.455\columnwidth, minimum height=13mm, anchor=north west] (u) at (0,0) {\leanname{Carleson.$\cdots$.TileStructure.Forest}{union\_$\mathcal{J}_6$}\\[1pt]
  \leancode{(hu$_1$ : u$_1\in$ t) :\\ $\textstyle\bigcup$ J $\in\mathcal{J}_6$ t u$_1$, (J : Set X)\\ \hspace*{1.2em}= $\mathcal{J}$ u$_1$}};
\node[fl, text width=0.455\columnwidth, minimum height=13mm, anchor=north west] (d) at ($(u.north east)+(2.5mm,0)$) {\leanname{Carleson.$\cdots$.TileStructure.Forest}{pairwiseDisjoint\_$\mathcal{J}_6$}\\[1pt]
  \leancode{($\mathcal{J}_6$ t u$_1$).PairwiseDisjoint\\ \hspace*{1.2em}(fun I $\mapsto$ (I : Set X))\\ \strut}};
\node[nl, text width=0.72\columnwidth, anchor=north] (L) at ($(u.south)!0.5!(d.south)+(0,-8mm)$) {\footnotesize\textbf{Lemma 7.6.1} (dyadic partition 2). \emph{We have}
  \[\mathcal{J}(\mathfrak{u}_1)=\mathop{\dot{\bigcup}}_{J\in\mathcal{J}'}J.\]\vspace*{-8pt}};
\draw[xe] (u.south) |- ($(L.north)+(-7mm,4mm)$) -- ($(L.north)+(-7mm,0)$);
\draw[xe] (d.south) |- ($(L.north)+(7mm,4mm)$) -- ($(L.north)+(7mm,0)$);
\node[xelab] at ($(L.north)+(0,4mm)$) {formalizes};
\node[tag, fill=fldraw, anchor=south west] at (u.north west) {FL};
\node[tag, fill=fldraw, anchor=south west] at (d.north west) {FL};
\node[tag, fill=nldraw, anchor=south west] at (L.north west) {NL};
\end{tikzpicture}
      \caption{An NL statement separated into two Lean lemmas.}
      \label{fig:factorization-united}
\end{figure}
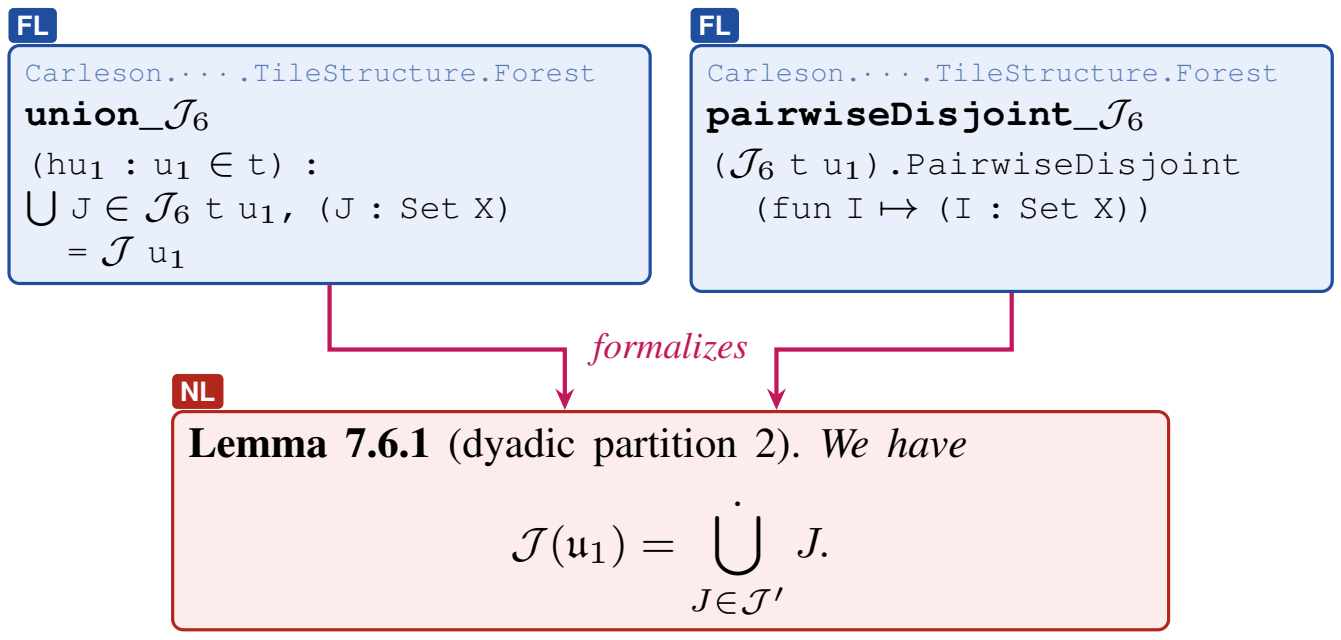

\begin{figure}[!ht]
    \centering
    \begin{tikzpicture}
\node[fl, text width=0.96\columnwidth, anchor=north] (F) at (0,0) {\leanname{Carleson.Classical.Approximation}{fourierConv\_ofTwiceDifferentiable}\\[1pt]
  \leancode{\{f : $\mathbb{R}\to\mathbb{C}$\} (periodicf : f.Periodic (2 * $\pi$))\\
   (fdiff : ContDiff $\mathbb{R}$ 2 f) \{$\varepsilon$ : $\mathbb{R}$\} ($\varepsilon$pos : $\varepsilon$ > 0) :\\
   $\exists$ N$_0$, $\forall$ N > N$_0$, $\forall$ x $\in$ Set.Icc 0 (2 * $\pi$),\\ \hspace*{1.2em}$\|$f x - S\_ N f x$\|$ $\le\varepsilon$}};
\node[nl, text width=0.455\columnwidth, minimum height=23.5mm, anchor=north east] (A) at ($(F.south)+(-1.25mm,-8.5mm)$) {\scriptsize\textbf{Lemma 11.2.3.} \emph{Let $f:\mathbb{R}\to\mathbb{C}$ be $2\pi$-periodic and twice continuously differentiable. Then}
  \[\sup_{x\in[0,2\pi]}|f(x)-S_Nf(x)|\to0\]\vspace*{-9pt}\\ \emph{as $N\to\infty$.}};
\node[nl, text width=0.455\columnwidth, minimum height=23.5mm, anchor=north west] (B) at ($(F.south)+(1.25mm,-8.5mm)$) {\scriptsize\textbf{Lemma 11.1.2} (convergence for smooth). \emph{There exists some $N_0\in\mathbb{N}$ such that for all $N>N_0$ and $x\in[0,2\pi]$ we have}
  \[|S_Nf_0(x)-f_0(x)|\le\tfrac{\epsilon}{4}.\]\vspace*{-6pt}};
\coordinate (top) at ($(F.south)+(0,-4mm)$);
\draw[line width=0.8pt, draw=xedge] (F.south) -- (top);
\draw[xe] (top) -| (A.north);
\draw[xe] (top) -| (B.north);
\node[xelab] at (top) {formalizes};
\node[tag, fill=fldraw, anchor=south west] at (F.north west) {FL};
\node[tag, fill=nldraw, anchor=south west] at (A.north west) {NL};
\node[tag, fill=nldraw, anchor=south west] at (B.north west) {NL};
\end{tikzpicture}
    \caption{One Lean lemma generalizing two NL statements.}
    \label{fig:generalization-united}
\end{figure}
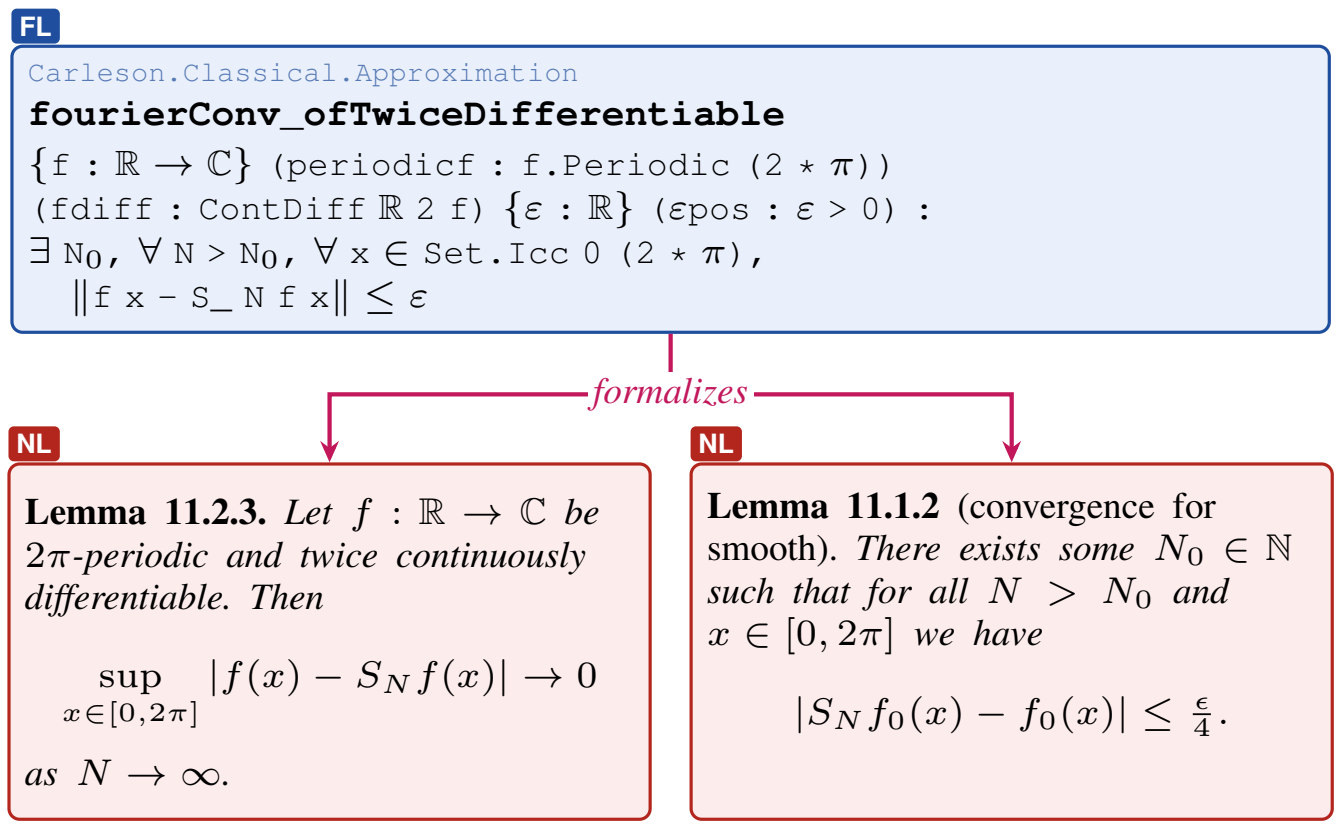

{Ideally there is a one-to-one correspondence of NL and FL formalized pairs, however the primary challenge is that the cross-edges are sparse and may be many-to-many.
A source statement may be split across several formal declarations, one formal declaration may serve several source statements, and some vertices have no counterpart.
Figures~\ref{fig:factorization-united} and~\ref{fig:generalization-united} illustrate why this relation need not be one-to-one.
}

Figure~\ref{fig:factorization-united} shows a split. Lemma 7.6.1 of the Carleson blueprint~\cite{becker2025blueprintformalizationcarlesonstheorem} states that $\mathcal{J}(u_1)$ is the disjoint union of its dyadic cubes; the formalization proves the two halves separately, as a union lemma and a pairwise-disjointness lemma, so this NL vertex has two cross-edges.

Figure~\ref{fig:generalization-united} shows the reverse. A single Lean lemma, \texttt{fourierConv\_ofTwiceDifferentiable}, proves uniform convergence of Fourier partial sums for twice-differentiable periodic functions, and it serves both Lemma 11.2.3 and Lemma 11.1.2, so this FL vertex has two cross-edges.


\subsection{Our Contributions}
{\begin{itemize}
        \item We construct a dataset for link prediction: NL-FL mathematical KGs built from papers and their associated formalization projects in the Lean community: six blueprinted Lean projects with 1,932 NL statements, 16,710 Lean declarations and 1,680 author-recorded cross-edges, and Tao's \emph{Analysis I} with 545 docstring correspondences.
        \item We combine standard components into a deterministic pipeline (gradient-boosted edge scores with maximum-weight bipartite matching) and a hybrid pipeline (the same scores deciding confident candidates and deferring uncertain ones to an LLM), reducing the cost of calling LLMs.
        \item We evaluate edge recovery on six blueprinted Lean projects with leave-one-project-out cross-validation, and test transfer to a textbook, Tao's \emph{Analysis I}, whose correspondences are recorded in Lean docstrings (Section~\ref{sec:results}).
        \item We apply the KG as a retrieval tool for autoformalization of a research paper, Luo and Bertozzi's convergence analysis of the graph Allen--Cahn scheme~\cite{luo_convergence_2017}: given the pipeline's proposed cross-edges to Mathlib, a frontier model formalized 23 of the paper's 27 numbered results with compiling proofs, against 20 with Axiomatic's search tools; 14 against 12 are proved in the paper's own setting (Section~\ref{subsec:autoformalization}).
    \end{itemize}
    }

The rest of the paper is organized as follows.\footnote{We release our code at \coderepo.}
Section~\ref{sec:background} reviews proof assistants, knowledge graphs, embeddings, decision models, and cross-layer graph alignment, and Section~\ref{sec:related} surveys related work. Section~\ref{sec:data} describes the six blueprinted projects and how we build the KG. Section~\ref{sec:methods} presents the featurization, the maximum-weight bipartite matching, and the deferral to an LLM. Section~\ref{sec:results} reports cross-project recovery and the held-out textbook, and Section~\ref{sec:conclusion} concludes.
\section{Background}\label{sec:background}
This section reviews the tools used in this paper: proof assistants and Mathlib, knowledge graphs, embedding techniques, decision models, and cross-layer graph alignment.
\subsection{Formal Proof Assistants}
    Formal language (FL) is a machine-checkable language for stating definitions, theorems, and proofs. Using a proof assistant, one constructs and checks formal proofs expressed in a mechanized formal logic. Lean \cite{moura2021lean} is one of the most popular proof assistants, with a package formalizing large parts of the existing mathematics implemented by Mathlib \cite{10.1145/3372885.3373824}. As of June 2026, Mathlib contains at least 308,129 declarations, 8.4 million dependency edges, and 7,563 modules~\cite{mathlib-network}.
    Mathlib {provides extensive coverage of foundational and undergraduate mathematics and increasingly includes} research-level mathematics. {This shared library supports} large-scale formalization projects. 
    The \texttt{leanblueprint} tool \cite{massot2020leanblueprint} lets project authors represent NL statements, proof dependencies, and corresponding Lean declarations in a shared dependency graph; these author-recorded links form the project's blueprint. 
\subsection{Knowledge Graphs}
    A knowledge graph (KG) is a directed, labeled graph that organizes data as a set of entities (vertices) and the typed relationships between them (edges), typically annotated with additional properties or an underlying ontology that constrains how entities and relations may be combined \cite{hogan2021knowledge}. 

    A graph-native representation supports both symbolic querying, e.g., traversing all prerequisites of a theorem, and statistical inference over the graph's structure, e.g., embedding vertices for similarity search, as discussed below in Section~\ref{subsec:embedding}. {For cross-representation validation, the graph also makes each proposed claim correspondence inspectable together with its local provenance and dependency neighborhood.}
\subsection{Embedding Techniques}\label{subsec:embedding}
An embedding {maps an object to} a dense, high-dimensional vector space in which geometric proximity is intended to approximate semantic proximity. 

The choice of embedding model is tied closely to the task it is asked to support. Lean Finder targets user-facing semantic search over Mathlib, fine-tuning embeddings on synthesized queries that emulate how mathematicians actually phrase searches, rather than on the informalized theorem statements used to train prior Lean search models \cite{lu2025lean}. Lean Finder embeds NL and Lean statements in one space.
\subsection{Decision Models}
Similarity alone does not decide a match, so a decision model scores a match from several features. A decision model is a function trained to map a feature vector describing a candidate pair, e.g., an NL statement and a Lean declaration, to a prediction of whether that pair reflects a true relationship, along with a confidence score that can be thresholded or ranked \cite{hastie2009elements}.
Gradient-boosted trees fit successive trees to the residual gradient of a loss function, incrementally reducing bias \cite{friedman2001greedy}.
\subsection{Cross-Layer Graph Alignment}
{Pairwise scores are independent and can conflict; for example, two statements may claim the same declaration. Blueprint recovery can be posed as link prediction under global constraints. Given local scores $s_{ij}$ for candidate edges $(i,j)\in V_{\mathrm{NL}}\times V_{\mathrm{FL}}$, the objective is to recover a globally consistent subset $\widehat E_C$ of the cross-edges while permitting null matches and limited non-unit degree. This differs from balanced one-to-one alignment: the correspondence graph is partial, typed, and potentially many-to-many. For a fixed score matrix, the Hungarian algorithm solves the one-to-one linear assignment problem in $O(n^3)$ time \cite{kuhn1955hungarian}; Section~\ref{sec:methods} uses it as the primary global-consistency operator, augmented by a private null column per row, which makes it a maximum-weight bipartite matching (Section~\ref{sec:methods}), and a second assignment pass.}


\section{Related Work}\label{sec:related}
\paragraph{TheoremGraph}
    TheoremGraph~\cite{ilin2026theoremgraph} is the closest prior work to this
    paper in attempting to construct bipartite relations between NL and FL. They
    parsed 11.7M theorem-like environments from arXiv papers and built directed
    dependencies, achieving 68.1\% precision as validated by a Kimi K2.5 LLM
    judge on a sample of 500 papers. On the formal side, a Lean 4
    elaborator-level extractor parsed 388,105 Lean declaration nodes and 11.3M
    typed edges. The bipartite relation is constructed by assigning an
    LLM-written NL slogan to every statement in both corpora, then embedding all
    slogans with Qwen3-Embedding-8B into a shared semantic space; a GPT-5.4 LLM
    judge approves 48\% and 87\% of pairs with cosine similarity above the
    $0.8$ and $0.9$ thresholds, respectively. Their NL extraction is restricted to theorem-like environments, whereas our parser retains a broader set of mathematically substantive environments.
\paragraph{Mathematical Knowledge Graph Constructions}
   Classical KG construction has three stages: ontology engineering, extraction, and fusion~\cite{Bian_2025}. In mathematics these stages were long addressed separately and by deterministic methods: ontology engineering in OntoMathPRO~\cite{nevzorova2014ontomathpro}, dependency extraction from proof-checker output for FL sources~\cite{bertot2000dependency}, rule-based and statistical extraction for NL sources~\cite{wang2022mathkg}, and Linked-Data fusion in MMLKG~\cite{mmlkg} and Mathlib's dependency tooling~\cite{mathlib-network}. These works do not explicitly model a bipartite correspondence between FL and NL representations. LLM-based systems such as AutoMathKG~\cite{Bian_2025} instead run all three stages with one generative model, at substantial inference cost and with the possibility of hallucinated relations.

\section{Data Curation}\label{sec:data}
This section describes the six blueprinted Lean projects that form our corpus and the pipeline that extracts their \LaTeX{} and Lean content into a single Neo4j KG.
\subsection{Datasets}

Our corpus consists of Lean projects from Lean's Reservoir package registry, accompanied by complete \LaTeX{} documents using the \texttt{leanblueprint} package.  The projects, complete and incomplete, span harmonic analysis, probability theory, dynamical systems, additive combinatorics, number theory, and differential topology. {The corpus comprises 1,932 NL statements and 16,710 Lean declarations (Table~\ref{tab:graphscale}) from six projects:}

    \begin{itemize}
        \item Carleson's theorem on convergence of Fourier series \cite{becker2025blueprintformalizationcarlesonstheorem}
        \item Brownian motion and stochastic integrals \cite{degenne2025formalization}
        \item Smooth ergodic theory \cite{erdogictheory}
        \item Polynomial Freiman-Ruzsa conjecture \cite{dilliesformalization}
        \item Fermat's Last Theorem \cite{buzzardformalization}
        \item h-principle and existence of sphere eversions \cite{vandoornformalization2023}
    \end{itemize}

    These projects were chosen  {because their author-provided blueprints supply gold-standard NL--FL correspondences}. Their snapshots and Lean toolchain and Mathlib versions are listed in Table~\ref{tab:datasets}. {Using projects from multiple authors reduces dependence on any single blueprinting style while retaining a common extraction format.}

\subsection{Data Ingestion}

    We use a Rust-based extractor to parse blueprinted \LaTeX{} documents: \texttt{latexpp}~\cite{faistlatexpp} first expands author-defined macros and resolves imports, a tree-sitter based parser~\cite{brunsfeld_tree-sitter_2026} then builds syntax trees, and the extractor returns JSON records containing content, labels, references, citations, document structure, and the Lean correspondence encoded by \texttt{leanblueprint}. The correspondence is used only as labels: before embedding, featurization and LLM judging we strip the \texttt{\textbackslash lean} and \texttt{\textbackslash uses} macros and the status markers \texttt{\textbackslash leanok}, \texttt{\textbackslash mathlibok} and \texttt{\textbackslash notready} from every statement. \LaTeX{} label names, which a partly formalized project also exposes, are kept for embedding and for one pairwise feature (Table~\ref{tab:pairwise-features}) and removed from LLM prompts. On the Lean side, a Lean-based metaprogramming tool extracts each declaration's signature, body, source order, and elaborated type-class information, and organizes the declarations into a dependency graph using compiler-reported dependencies; the results are stored in JSON.
    
    We ingest the \LaTeX{} entities, Lean declarations, and blueprint relations into Neo4j, a property-graph database, via Cypher queries~\cite{robinson2015graph}. We form \texttt{:CONTAINS}, \texttt{:REFERS\_TO}, \texttt{:FOLLOWS}, and \texttt{:CITES} edges between \LaTeX{} entities. We filter out structural environments, retaining environments such as ``theorem'' and ``lemma'' together with other mathematically substantive prose; edges incident to removed nodes are reattached to the closest retained ancestor. For Lean, we form \texttt{:DEPENDS\_ON} edges between declarations and \texttt{:FORMALIZES} edges from declarations to their corresponding \LaTeX{} statements. We exclude tactic invocations and structural Lean commands, so the KG contains declaration-level nodes rather than proof-script events.

\section{Methods}\label{sec:methods}
Our method has three stages illustrated in Figure~\ref{fig:pipelines}. First, we featurize candidate NL--FL pairs and score them with gradient-boosted models.
Then we select a globally consistent set of cross-edges by maximum-weight bipartite matching. 
Finally, in the hybrid pipeline, the GBM defers only uncertain candidates to an LLM.
\subsection{Featurization}

Given a Lean or \LaTeX{} statement, we use Lean Finder \cite{lu2025lean} to embed it in a shared NL-FL embedding space. Each environment or declaration is represented as a normalized vector, allowing us to measure cosine similarity between and within Lean and \LaTeX{} statements. We add metadata from each statement's KG node, such as module name, statement kind, and dependency-set size.


We train two gradient-boosted decision tree models (GBMs) per fold: a \textit{pairwise} model scoring candidate NL-FL matches on eight numeric features and their declaration type (Table~\ref{tab:pairwise-features}), and a \textit{joint} model scoring whether two FL declarations co-formalize a NL statement (Table~\ref{tab:joint-features}). In each fold, the GBM is trained on five projects, with the implementation and hyperparameters given in Appendix~\ref{app:features}; then, we evaluate on the held-out sixth project.

\subsection{Maximum-Weight Bipartite Matching}
\begin{figure*}[!ht]
    \centering
    \begin{tikzpicture}[
  font=\scriptsize\sffamily,
  every node/.style={align=center},
  proc/.style={rectangle, rounded corners=3pt, line width=0.6pt, minimum height=8mm, inner sep=2.5pt},
  nlnode/.style={proc, draw=nldraw, fill=nlfill, minimum width=11mm},
  gbm/.style={proc, draw=gbmdraw, fill=gbmfill, text width=17mm},
  dec/.style={diamond, aspect=2, draw=decdraw, fill=decfill, line width=0.6pt, inner sep=0pt, minimum width=25mm, minimum height=12.5mm, text width=14mm},
  edge/.style={proc, draw=xedge, fill=edgefill, text width=27mm},
  stop/.style={proc, draw=stopdraw, fill=stopfill, text width=13mm},
  llm/.style={proc, draw=llmdraw, fill=llmfill, text width=30mm},
  ar/.style={-{Stealth[length=3.5pt,width=3pt]}, line width=0.6pt, draw=black!75},
  lab/.style={font=\scriptsize\sffamily\bfseries, fill=white, inner sep=1pt},
  lyes/.style={lab, text=okgreen}, lno/.style={lab, text=nored}, lgray/.style={lab, text=black!55},
  panel/.style={font=\footnotesize\bfseries, anchor=south west}
]
\node[nlnode] (a0) at (0,0) {NL\\statement};
\node[gbm, right=5mm of a0] (a1) {Pairwise GBM\\scores all\\candidates};
\node[dec, right=5mm of a1] (a2) {Hungarian\\round 1};
\node[edge, above=5mm of a2] (a2e) {+ primary\\\textsf{FORMALIZES} edge};
\node[gbm, right=13mm of a2] (a3) {Joint GBM:\\second\\column?};
\node[dec, right=8mm of a3] (a4) {Hungarian\\round 2};
\node[edge, above=5mm of a4] (a4e) {+ second\\\textsf{FORMALIZES} edge};
\node[stop, right=13mm of a4] (a5) {stop};
\draw[ar] (a0) -- (a1); \draw[ar] (a1) -- (a2);
\draw[ar] (a2) -- node[lyes,right]{add} (a2e);
\draw[ar] (a2) -- node[lno, above=0.3mm]{unmatched} (a3);
\draw[ar] (a2e.east) -| (a3.north);
\draw[ar] (a3) -- node[lyes]{yes} (a4);
\draw[ar] (a4) -- node[lyes,right]{add} (a4e);
\draw[ar] (a4) -- node[lno, above=0.3mm]{unmatched} (a5);
\draw[ar] (a3.south) -- ++(0,-6.5mm) -| node[lno, pos=0.25]{no} (a5.south);
\node[panel] at ($(a0.north west)+(0,10mm)$) {(a) Deterministic pipeline};
\begin{scope}[yshift=-37mm]
\node[nlnode] (b0) at (0,0) {NL\\statement};
\node[gbm, right=5mm of b0] (b1) {Pairwise GBM\\scores; keep\\top 10};
\node[dec, right=5mm of b1] (b2) {Decide or defer\\(GBM score)};
\node[edge, above=5mm of b2] (b2e) {+ \textsf{FORMALIZES} edge\\(no LLM call)};
\node[stop, below=5mm of b2, text width=27mm] (b2d) {drop\\(no LLM call)};
\node[llm] (b3) at (a4.center |- b2.center) {LLM decides deferred\\candidates\\(one call per statement)};
\node[edge, above=5mm of b3] (b3e) {+ \textsf{FORMALIZES} edge\\(LLM accept)};
\node[stop, below=5mm of b3, text width=27mm] (b3d) {drop\\(LLM reject)};
\draw[ar] (b0) -- (b1); \draw[ar] (b1) -- (b2);
\draw[ar] (b2) -- node[lyes,right]{$\ge t_{\text{accept}}$} (b2e);
\draw[ar] (b2) -- node[lno,right]{$\le t_{\text{reject}}$} (b2d);
\draw[ar] (b2) -- node[lgray]{defer (gray zone)} (b3);
\draw[ar] (b3) -- node[lyes,right]{accept} (b3e);
\draw[ar] (b3) -- node[lno,right]{reject} (b3d);
\node[panel] at ($(b0.north west)+(0,10mm)$) {(b) Hybrid pipeline};
\end{scope}
\end{tikzpicture}
    \caption{The two pipelines. (a) Deterministic: pairwise GBM scores feed a Hungarian assignment with a private null column per NL row (threshold $t_a$); rows whose runner-up passes the joint GBM ($t_b$) get a second assignment over unclaimed FL columns. (b) Hybrid: the GBM decides confident top-10 candidates and defers the gray zone to the LLM, in one call per statement.}
    \label{fig:pipelines}
\end{figure*}
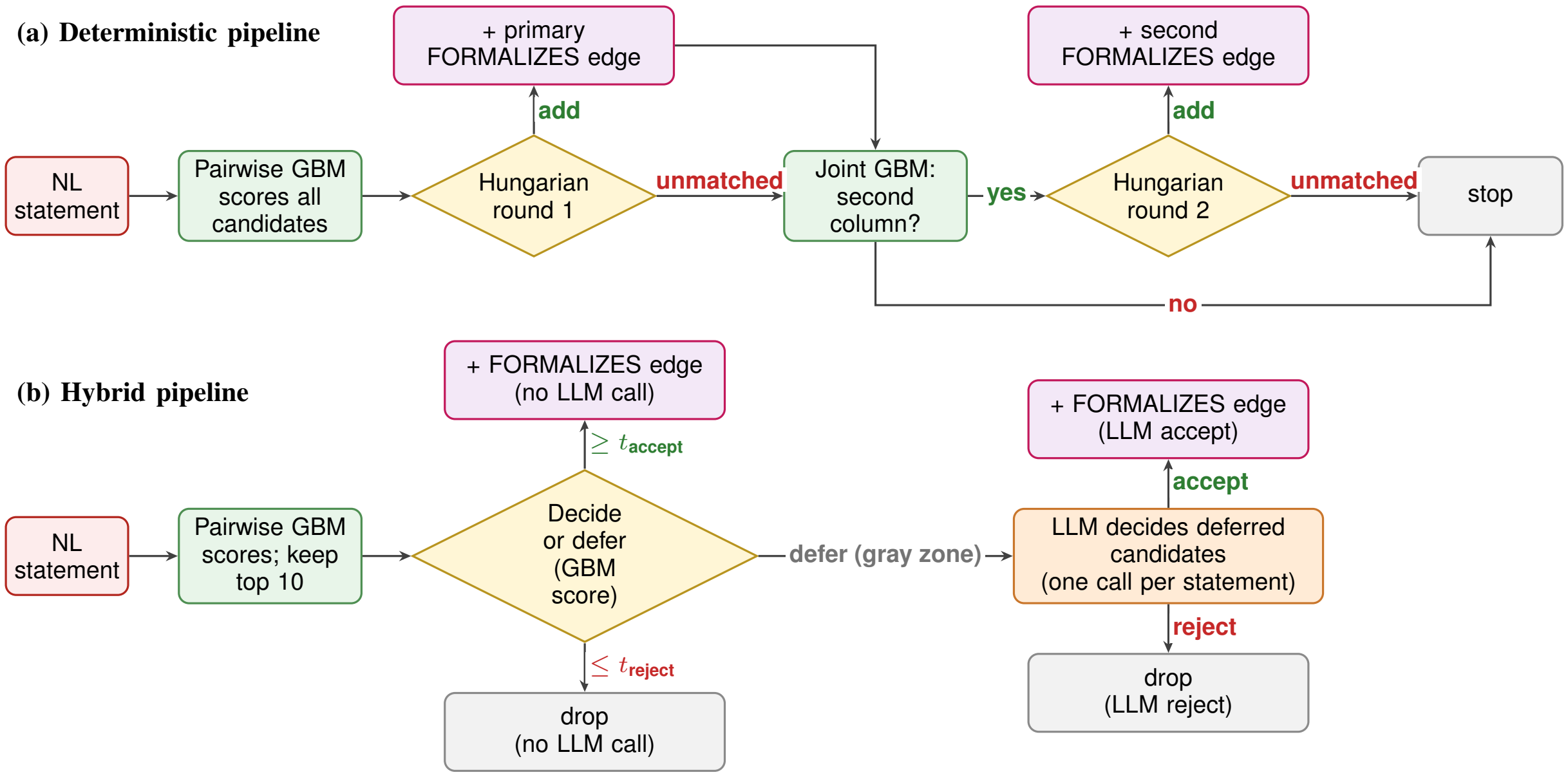

{Given pairwise and joint GBM scores, we infer a constrained set of cross-layer edges. We arrange the scores in a cost matrix with one row per NL statement and one column per FL declaration. Most NL statements match a single FL declaration and most FL declarations a single statement, so one assigned column per row recovers most reference edges; Table~\ref{tab:degree} gives the degree counts and recall ceilings. Allowing a second assigned column for selected rows raises the ceiling further, and the joint GBM predicts when to allow it; Figure~\ref{fig:pipelines}(a) depicts the full procedure.}

{Our solver approximates this correspondence relation by an asymmetric capacitated assignment: a flagged row may claim a second column, while every FL declaration keeps unit capacity across both assignment passes. Because FL declarations with several NL edges are rare (Table~\ref{tab:degree}), unit column capacity costs little recall.}

\begin{table}[H]\centering
\caption{Degree of matched vertices and one-slot recall ceilings (1,680 reference edges, pooled).}\label{tab:degree}
\begin{tabular}{lrrrr}\toprule
 Side & matched & deg.\,1 & deg.\,$\ge$2 & ceiling\\\midrule
 NL rows, 1 column & 1,439 & 1,289 & 150 & 85.7\%\\
 NL rows, $\le$2 columns & & & & 94.6\%\\
 FL columns, 1 row & 1,669 & 1,658 & 11 & 99.3\%\\\bottomrule
\end{tabular}\end{table}

For the primary pass, the cost matrix is constructed from the pairwise GBM's output, with two adjustments before the solver runs. First, hard gates assign a large cost to selected NL/Lean kind pairs (e.g., NL \texttt{remark}/\texttt{example} and Lean \texttt{ctor}/\texttt{axiom}/\texttt{opaque}), removing them from consideration.


Second, we allow a row to stay unmatched: Hungarian assignment would force every row to receive a column, even when the right answer is ``no match.'' We add one private ``null'' column per NL row, reachable only by that row, at fixed cost $1-t_a$; a row is assigned a real Lean declaration only if its pairwise GBM score exceeds $t_a$, and stays unmatched otherwise. Since a real edge costs $1-s_{ij}$ and the null column $1-t_a$, minimizing total cost is equivalent to maximizing $\sum (s_{ij}-t_a)$ over matched edges: the pass solves a maximum-weight bipartite matching, so a row whose best score exceeds $t_a$ still stays unmatched when its column is worth more to another row.
    
After the primary assignment, every row's runner-up candidate is scored by the joint GBM; rows whose joint score clears a second threshold $t_b$ are ``flagged,'' and a second assignment (restricted to Lean columns no primary assignment has claimed, with the same null columns at the same $t_a$) is solved over just the flagged rows, granting a second edge wherever it succeeds.
    
Both thresholds are {selected jointly on the five training projects within each leave-one-project-out fold by grid search over precision and recall} for the primary-plus-second-slot pipeline, including hard gates, with $F_2$ as the objective ($F_\beta$ with $\beta=2$, which favors recall). We prioritize recall because false positives can be pruned downstream, whereas omitted edges are unavailable to later stages. For the model fit to all six projects, the selected operating point is $t_a=0.05$, $t_b=0.15$.
\subsection{Deferring Uncertain Edges to an LLM}

Scoring every candidate with the pairwise GBM and assigning by the Hungarian algorithm is inexpensive, but performance is weakest where the model is least confident. Judging every candidate with an LLM is costly at this scale---the candidate pool reaches millions of pairs per project---and would re-evaluate many pairs that the GBM classifies confidently. We therefore let the GBM decide where it is confident and defer to the LLM elsewhere, as in learning to defer~\cite{madras2018predict,mozannar2020consistent}: calibrated scores (Appendix~\ref{app:features}) decide the high- and low-confidence regions, and the ambiguous middle, the \emph{gray zone}, is deferred to the LLM (Figure~\ref{fig:pipelines}).
    
    For each NL statement, we take the top 10 candidates by pairwise GBM score and divide them into three tiers: candidates scoring at least $t_{\text{accept}}$ are accepted without an LLM call, those scoring at most $t_{\text{reject}}$ are rejected, and the remainder are deferred to the LLM. Pooled across all six projects in either run (Opus 5 and 5.5 select the same per-fold thresholds), this yields 853 no-call accepts at 87.8\% precision,  16,158 no-call rejects and 2,099 deferred candidates (11.0\% of 19,110); of the 1,932 pooled NL statements, 1,246 (64.5\%) have at least one deferred candidate, each resolved by a single LLM call covering all of that statement's gray-zone candidates together (prompt in the code repository, \coderepo). The thresholds $t_{\text{accept}}$ and $t_{\text{reject}}$ are selected per fold by maximizing $F_2$ on the training projects using verdicts from the same LLM that adjudicates in that run (Claude Opus 5 or 5.5); the pair is Chow's two-threshold reject rule~\cite{chow1970optimum}, with the reject region deferred to the LLM.\footnote{Prompt quality also materially affected performance. On a 67-row {development} slice evaluated with \texttt{gemini-3.1-pro-preview}, drawn from \texttt{sphere-eversion}'s own gray-zone candidates, an initial prompt achieved 0.716 gray-zone precision: false accepts clustered on near-duplicate candidates, while false rejects arose when the model over-applied the ``proof ingredient, not a real match'' exclusion to lemmas credited by the blueprint. Requiring a grounded justification, emphasizing imperfect retrieval, and defaulting uncertain judgments to no match raised gray-zone precision to 0.862 (false accepts 19$\to$8; false rejects 6$\to$4).} This prompt was developed once, on a development slice drawn from \texttt{sphere-eversion} whose rows remain in that project's test fold, and is used unchanged in every fold and verbatim with Claude Opus 5 and 5.5. When selected over all six projects, we find $t_{\text{accept}} = 0.90$ and $t_{\text{reject}} = 0.05$. Recall saturates near 0.90 as 10.4\% of true edges never appear among the pairwise GBM's top ten candidates.

\section{Results}\label{sec:results}
{We first evaluate recovery of hidden cross-layer edges against author-recorded blueprint links. Precision and recall therefore measure agreement with the source-recorded correspondence graph, not truth of the underlying mathematics or completeness of the blueprint. We then study transfer to a textbook and autoformalization.}

\subsection{Cross-Project Recovery}

To evaluate our method in a low-data regime, we employ {leave-one-project-out} cross-validation \cite{hastie2009elements}. In each fold, we train the gradient-boosted models and tune hyperparameters on five projects, then evaluate once on the sixth. We report precision, recall, $F_1$, and $F_2$, where
    \begin{equation}
    F_\beta = (1 + \beta^2) \frac{\text{precision} \cdot \text{recall}}{(\beta^2 \cdot \text{precision}) + \text{recall}}.
    \end{equation}
{Reported precision, recall, $F_1$, and $F_2$ are pooled by summing true positives, false positives, and false negatives across all six held-out folds and computing each metric once from the pooled counts. Per-project performance varies substantially, by about 15--30 points for every method, reflecting differences in graph scale and blueprint style across projects. Table~\ref{tab:perfold} collects precision and recall by project for the three methods admitting a pooled decomposition, and Table~\ref{tab:perfold-counts} the underlying counts. }

We benchmark our pipeline against a cosine-similarity threshold and a naïve LLM judge. For the cosine baseline, we accept an NL--FL edge when its Lean Finder cosine similarity exceeds $\tau$. The threshold is {selected using only the five training projects in each fold}.

For the LLM judge scheme, we provide the top 10 candidates for each NL statement by cosine similarity, the standard first-stage ranker for NL--FL retrieval~\cite{lu2025lean,ilin2026theoremgraph} and hence our baseline, alongside their similarity scores, to an LLM judge. The judge independently determines whether there is a match, partial match, or no match, using the prompt in the code repository, \coderepo. The judge and the hybrid apply the same strict rule: a Lean declaration more general or more specific than the NL statement is not a match. We use Claude Opus 5 and Claude Opus 5.5 on high effort, although we observed similar performance across Claude Opus 5, Claude Sonnet 5, and Gemini 3.1 Pro Preview.
\begin{table}[H]
    \centering
    \caption{Method comparison under leave-one-project-out cross-validation.}
    \label{tab:loocvperformance}
    \begin{tabular}{lccccc}
    \toprule
    Model & Prec. & Recall & $F_1$ & $F_2$ & Cost\\
    \midrule
    Lean Finder cosine & 0.293 & 0.652 & 0.405 & 0.524 & -\\
    LLM Judge (Opus 5)   
    & 0.694&	\textbf{0.874}	&0.774& 	0.831 &	\$98.91 \\
    LLM Judge (Opus 5.5)                    & 0.721&	0.866 &0.787& 	\textbf{0.832}&	\$68.57 \\
    Deterministic Pipeline & 0.695&	0.774&	0.733&	0.757 & -\\
    Hybrid Pipeline (Opus 5)          & 0.821 &0.801	&0.811	&0.805 &	\$42.91\\
    Hybrid Pipeline (Opus 5.5)           & \textbf{0.837}	&0.796	&\textbf{0.816}	&0.804&	\$28.23\\
    \bottomrule
    \end{tabular}
\end{table}

Table~\ref{tab:loocvperformance} compares the methods. The Lean Finder cosine threshold is dominated across all reported metrics. The LLM judge maximizes recall and $F_2$ at an API cost of $\$68.57$. The deterministic pipeline nearly matches the precision of LLM judge without API inference cost, while trailing on recall and $F_2$; however, it substantially improves recall and $F_2$ over the cosine baseline. The hybrid pipeline achieves the highest precision and $F_1$, improving them by 11.6 and 2.9 percentage points over the LLM baseline at 41\% of its API cost. A paired bootstrap over NL statements within each project (10,000 resamples) gives 95\% intervals of $[+1.3, +4.6]$ points for the $F_1$ gain and $[+9.2, +14.0]$ for the precision gain; resampling whole projects widens the $F_1$ interval to $[-3.7, +8.7]$, reflecting the per-project variation in Table~\ref{tab:perfold-counts}. This gain comes with decreases of 7.0 points in recall and 2.8 points in $F_2$.

\begin{table}[H]
    \centering
    \caption{Graph scale and deferral load by project. Candidate pairs is $|V_{\mathrm{NL}}|\times|V_{\mathrm{FL}}|$ before any filtering; Deferred is the share of each project's top-10 candidate pairs that fall in the gray zone (Section~\ref{sec:methods}) after hard gating.}
    \label{tab:graphscale}
    \begin{tabular}{lrrrr}
    \toprule
    Project & $|V_{\mathrm{NL}}|$ & $|V_{\mathrm{FL}}|$ & Cand. pairs & Deferred\\
    \midrule
    Brownian motion   & 599   & 1{,}354  & 811{,}046     & 9.5\%\\
    Carleson          & 180   & 3{,}420  & 615{,}600     & 21.9\%\\
    ErgodicTheory     & 602   & 4{,}742  & 2{,}854{,}684 & 7.5\%\\
    Fermat's Last Thm.& 255   & 4{,}504  & 1{,}148{,}520 & 14.3\%\\
    PFR               & 218   & 1{,}212  & 264{,}216     & 10.7\%\\
    Sphere eversion   & 78    & 1{,}478  & 115{,}284     & 15.5\%\\
    \midrule
    Total (6 projects) & 1{,}932 & 16{,}710 & 5{,}809{,}350 & 11.0\%\\
    \bottomrule
    \end{tabular}
\end{table}


Table~\ref{tab:graphscale} reports graph scale and deferral load per project. Pooled across all six projects, the corpus comprises 1,932 NL statements and 16,710 Lean declarations, yielding 5.81 million candidate NL--FL pairs before any filtering. The pairwise GBM scores every pair and each NL statement's top 10 candidates are split into accept, reject and defer tiers (Section~\ref{sec:methods}); of these top-10 candidate pairs, 11.0\% (2,099 of 19,110) fall in the gray zone deferred to the LLM, so only 0.036\% of the full candidate-edge universe ever reaches that stage. At the level of NL statements rather than candidate pairs, 1,246 of the 1,932 statements (64.5\%) require at least one LLM call.

{We measured the latency and memory of the two automatic pipeline stages. On a single core of a laptop CPU (Intel Core i7-1260P), training one leave-one-project-out GBM fold and then densely featurizing and scoring the full candidate matrix for Carleson (180$\times$3,420 = 615,600 pairs) took 3.6s, 7.6s, and 0.5s respectively (11.7s combined); Hungarian assignment over the largest project's candidate matrix, ErgodicTheory (602$\times$4,742 = 2.85 million pairs), completed in 0.06s. Peak process memory stayed under 400\ MB throughout, dominated by the GBM and embedding libraries rather than the candidate matrices themselves. We do not have a comparable direct measurement of end-to-end wall-clock time for the specific Opus-5 LLM adjudication run reported in Table~\ref{tab:loocvperformance}, which issues synchronous API calls across 10 concurrent workers; as a rough point of reference, a similarly sized batched run of 8,388 LLM judge calls completed via the Vertex Batch API in under 11 minutes.}

\subsection{Transfer to a Textbook}

We apply our framework to Terence Tao's \textit{Analysis I} \cite{tao2006analysis} and its corresponding Lean formalization \cite{analysisformalization}. This tests transfer from the paper-based projects used for training to a more expository textbook. The source does not use \texttt{leanblueprint}; instead, Lean docstrings record correspondences between the text and declarations. We evaluate against these docstring links in Table~\ref{tab:taoresults}. We use the deterministic and hybrid pipelines trained on the six Lean projects, and test on \textit{Analysis I}.
We omit \LaTeX{} environments of type ``exercise'' and ``example,'' which account for 45\% of the docstring correspondences (443 of 988; 545 edges remain). Accordingly, Table~\ref{tab:taoresults} evaluates only the retained non-exercise, non-example subset. Exercises are both out of distribution for the GBM and frequently refer to content stated elsewhere; for example, the pipeline cannot currently resolve ``Prove Theorem $X$.'' More comprehensive graph traversal is needed to handle such references.

\begin{table}[H]
    \centering
    \caption{Recovery of docstring correspondences on the retained non-exercise, non-example subset of \textit{Analysis I}.}
    \label{tab:taoresults}
    \begin{tabular}{lccccc}
    \toprule
    Model & Prec. & Recall & $F_1$ & $F_2$ & Cost\\
    \midrule
    Lean Finder & 0.402 & 0.323 & 0.358 & 0.336 & -\\    
    Lean Finder + Opus 5 & 0.672 & \textbf{0.743} & \textbf{0.706} & \textbf{0.728} & \$17.22 \\
    Lean Finder + Opus 5.5 & 0.672 & 0.739 & 0.704 & 0.725 & \$11.33 \\
    Deterministic Pipeline & 0.594 & 0.400 & 0.478 & 0.428 & -\\
    Hybrid Pipeline (Opus 5)          & 0.727 & 0.459        & 0.562 & 0.495 & \$7.97 \\
    Hybrid Pipeline (Opus 5.5)           & \textbf{0.732} & 0.451   & 0.558 & 0.489 & \$5.54\\
    \bottomrule
    \end{tabular}
\end{table}

Performance decreases for all methods on the textbook. Lean Finder recall falls to $32.3\%$, indicating a distribution shift from the paper-based corpus. We hypothesize that textbook-style exposition is out of distribution for the GBM. The deterministic pipeline improves precision by 19.2 points and recall by 7.7 points over Lean Finder. The hybrid pipeline attains the highest precision, $73.2\%$, at the lowest LLM cost, $\$5.54$, while Lean Finder with an LLM judge attains the best recall, $F_1$ and $F_2$ ($74.3\%$, $70.6\%$, $72.8\%$) at two to three times the cost. The hybrid loses recall in its GBM front end, not in its LLM. Of the 299 core edges it misses, the LLM rejects 6; 17 lie on remark statements, which the a-priori gate excludes; and 276 are either outside the GBM's top ten candidates or score at most $t_{\text{reject}}$. Of these 276, 157 are in Lean Finder's top ten, and the LLM judge recovers 148 of them.

\subsection{Autoformalization with the KG}\label{subsec:autoformalization}
We test the generation setting on an autoformalization task, using Claude Opus 4.8, via Claude Code, to formalize ``Convergence of the Graph Allen--Cahn Scheme'' (Luo \& Bertozzi, 2017)~\cite{luo_convergence_2017} with our KG. This section has proven to be challenging to autoformalize internally using other blueprinting methods. Given that the paper does not have a complete formalization, let alone a blueprinted one, we treat Mathlib as the FL side of the KG and run our deterministic pipeline (Section~\ref{sec:methods}) to propose cross-edges from the paper's environments to Mathlib declarations.
The graph Allen--Cahn scheme sits between discrete graph theory, variational analysis, and partial differential equations. Replacing the Laplacian with a graph Laplacian $L$ turns the Allen--Cahn equation into a system of ordinary differential equations, $u_t=-\varepsilon Lu-\varepsilon^{-1}\nabla W(u)$, the gradient flow of a graph Ginzburg--Landau energy, and the scheme is its semi-implicit time discretization. The paper's maximum-principle and energy arguments are thus PDE arguments carried out in finite dimensions, where Mathlib's linear algebra and real analysis suffice; the continuum equation would also need Sobolev spaces on bounded domains and existence theory, which Mathlib lacks as of October 2026. We chose the paper because it sits at this boundary: the methods are those of PDE, but the setting is one current libraries can reach.

Claude Opus 4.8 was run in Claude Code with \texttt{xhigh} effort and \texttt{ultracode}, so it could dispatch subagents to write and check Lean. It was given a built Lean environment, the paper's \LaTeX{} source, and the Neo4j model context protocol (MCP) server exposing the KG and the proposed cross-edges. It was prompted once per section of the paper, each section building on the earlier ones, and instructed to produce complete, faithful proofs that compile (prompt in the code repository, \coderepo).

Of the 28 environments parsed from the \LaTeX{}, excluding structural environments such as ``document'' and ``section'', the pipeline proposed cross-edges for 9 (10 in total), which seeded the agent's traversal of the Mathlib subgraph. Prompted only with ``Proceed to formalize Section~$n$'', the agent formalized 23 of the 27 numbered results with compiling proofs in 5.5 hours (an estimated \$180.05 at API rates): 1,703 lines of Lean with no \texttt{sorry} and only standard axioms, covering Sections~2, 3 and~5 in full (Table~\ref{tab:autoform}). Axiomatic's Mathlib search tools~\cite{axiomaticai}, used interactively over two sessions, covered 20. Compiling is weaker than proving the paper's result: a compiled declaration may prove a special case, or take a step of the proof as a hypothesis. Figure~\ref{fig:autoform-bipartite} grades each run's edges result by result.

\begin{table}[H]
    \centering
    \caption{Numbered results of Luo \& Bertozzi (2017) with a compiled Lean proof, and of these the results proved in the paper's own setting: the statement concerns the paper's scheme and hypotheses, and no step of the proof is taken as a hypothesis.}
    \label{tab:autoform}
    \begin{tabular}{lccc}
    \toprule
    Section & Paper & Axiomatic & KG (ours)\\
    \midrule
    \S2 Maximum principle & 9 & 8 & 9\\
    \S3 Energy method & 7 & 6 & 7\\
    \S4 Spectral truncation & 7 & 4 & 5\\
    \S5 Multiclass & 2 & 2 & 2\\
    Appendix & 2 & 0 & 0\\
    \midrule
    Total & 27 & 20 & 23\\
    \quad proved in the paper's setting & --- & 12 & 14\\
    Lean lines & --- & 1,807 & 1,703\\
    \bottomrule
    \end{tabular}
\end{table}

We find that the KG run is also more faithful where the two overlap. The KG run proves Proposition~2 at a local rather than a global minimum, for both Laplacians; carries out the change of variables of Proposition~6 rather than assuming it; restricts fidelity to labeled nodes in Proposition~5; and proves the variational form of Proposition~12, where the Axiomatic run proves only a coordinatewise minimizer. 
It also found two errors in the source: the loose bound of Lemma~2 fails at the printed stepsize $2.1$ (the threshold is about $1.96$), and Lemma~3's $G_{dt}$ drops a cancellation. Neither run formalized the Section~4 counterexample or the appendix results, which need tools absent from Mathlib.
Both runs take some key steps as hypotheses, notably the energy decrease behind Proposition~13. Counting only the results proved in the paper's own setting, the KG run proves 14 and the Axiomatic run 12 of the paper's 27 numbered results.

\section{Conclusion}\label{sec:conclusion}

{We formulated natural--formal correspondence as link prediction on a bipartite mathematical knowledge graph. Learned edge scores and deferral of uncertain edges to an LLM improve edge precision and $F_1$ over an LLM-only baseline while reducing API cost; with maximum-weight bipartite matching in place of the LLM, the same scores give a pipeline with no API cost. The textbook experiment exposes distribution shift, and the autoformalization trace illustrates how retrieved vertices and dependency neighborhoods can enter proof construction. As the labeled corpus grows, improved GBM discrimination may increase precision and recall while reducing the fraction of NL nodes deferred to the LLM, so we anticipate more favorable scaling for the hybrid pipeline as the dataset expands.}

{Rapid proof generation shifts part of the bottleneck from producing formal artifacts to validating and digesting their relation to source claims. The correspondence graph records what the formal object is intended to formalize, where that link is uncertain, and which source statements remain unsupported. This graph does not decide whether the scientist asked the right question, but it makes the chain from question to statement to formal artifact more explicit and auditable. Future work should study typed cross-layer relations, genuinely many-to-many graph alignment, broader datasets, and human audit burden---including the time required to inspect assumptions, dependency paths, and source fidelity. 
}

\section*{Acknowledgments}


This work is supported by the DARPA Exponentiating Mathematics program under contract number DOD HR001126CE054 and O2605-097-089-267F7P.  For M. Sottile, this work was performed under the auspices of the U.S. Department of Energy by Lawrence Livermore National Laboratory under Contract DE-AC52-07NA27344.   We acknowledge the use of Claude Code for several implementation tasks.  

\bibliographystyle{ieeetr}

\bibliography{bibliography}

\appendices

\section{Pairwise and Joint Feature Vectors and GBM Training}
\label{app:features}
This appendix lists the features used by the two GBMs: the pairwise model scores a candidate NL--FL pair (Table~\ref{tab:pairwise-features}), and the joint model scores whether two FL declarations together formalize one NL statement (Table~\ref{tab:joint-features}).

\textit{GBM training.} Each GBM is an XGBoost classifier with logistic objective, depth 3, learning rate 0.05 and subsampling 0.8, grown to at most 500 trees with early stopping on AUC-PR over a 15\% validation split of the fold's training projects. Sample weights give each project equal total weight and balance positives and negatives within it. Scores are calibrated by isotonic regression fit on the same validation split.

\begin{table*}[!t]
\centering
\caption{Pairwise GBM feature vector.}
\label{tab:pairwise-features}
\begin{tabular}{@{}l p{5.4in}@{}}
\toprule
Feature & Definition \\
\midrule
$\mathrm{cos}$ &
Cosine similarity from the Lean Finder embedding \\
$\mathrm{rr\_product}$ &
$\mathrm{rr\_forward} \cdot \mathrm{rr\_reverse}$, where $\mathrm{rr\_forward}=1/\mathrm{rank}(j)$ ranks FL candidates by $\mathrm{cos}$ within NL row $i$, and $\mathrm{rr\_reverse}=1/\mathrm{rank}(i)$ ranks NL candidates by $\mathrm{cos}$ within FL column $j$ \\
$\mathrm{cos\_zscore}$ &
$(\mathrm{cos}_{ij}-\mu_i)/\sigma_i$, with $\mu_i,\sigma_i$ the mean/std of $\mathrm{cos}$ over the full candidate row for $i$ (all FL declarations in the project, not only the sampled subset) \\
$\mathrm{jaccard\_text}$ &
Token-set Jaccard between BPE-tokenized NL \LaTeX{} and Lean \texttt{typeFull} text (\LaTeX{} scaffolding and domain stopwords stripped) \\
$\mathrm{label\_name\_jaccard}$ &
Token-set Jaccard between the NL environment's \texttt{\textbackslash label\{\}} slug and $j$'s unqualified (last-component) name \\
$\mathrm{title\_name\_jaccard}$ &
Same Jaccard construction against the optional \texttt{\textbackslash begin\{thm\}[Title]} bracket text \\
$\mathrm{rare\_numeral\_shared\_count}$ &
Count of distinct $\geq$2-digit numerals appearing in both the NL \LaTeX{} and $j$'s \texttt{typeFull} \\
$\mathrm{symbol\_binder\_jaccard}$ &
Token-set Jaccard between single-letter/subscripted \LaTeX{} symbols in the NL text and single-letter (unicode-subscript-normalized) identifiers in \texttt{typeFull} \\
$\mathrm{kind\_pair}$ &
NL kind and Lean declaration kind each collapsed to definition-like/claim-like, then crossed: \texttt{def\_def} / \texttt{def\_thm} / \texttt{thm\_def} / \texttt{thm\_thm} (4-valued categorical, one-hot encoded) \\
\bottomrule
\end{tabular}
\end{table*}

\begin{table*}[!t]
\centering
\caption{Joint GBM feature vector.}
\label{tab:joint-features}
\begin{tabular}{@{}l p{5.4in}@{}}
\toprule
Feature & Definition \\
\midrule
$\mathrm{dep\_cosine}$ &
$\lvert S_a \cap S_b\rvert / \sqrt{\lvert S_a\rvert \cdot \lvert S_b\rvert}$, where $S_a,S_b$ are the two declarations' statement-level dependency sets (type-signature references, not proof body; from the raw per-project extractor JSON) \\
$\mathrm{order\_proximity}$ &
$1/(1+\lvert \mathrm{order}(a)-\mathrm{order}(b)\rvert)$ if $a,b$ share a Lean module, else $0$, where $\mathrm{order}$ is sequential declaration position within the module \\
$\mathrm{proof\_length\_parity}$ &
$-\lvert \ln(1+\ell_a) - \ln(1+\ell_b)\rvert$, the negative absolute gap in log proof-body character length \\
\bottomrule
\end{tabular}
\end{table*}

\begin{table}[t]
  \centering
  \caption{Source projects with the Lean toolchain and Mathlib revision
  (first 12 hex digits) of each snapshot. Brownian motion and FLT are tagged
  releases, ergodic theory is tag \texttt{v1.2.0}, and the remaining projects are
  \texttt{master} snapshots from 2026-07-31.}
  \label{tab:datasets}
  \footnotesize
  \setlength{\tabcolsep}{3pt}
  \renewcommand{\arraystretch}{1.1}
  \begin{tabularx}{\columnwidth}{@{}>{\raggedright\arraybackslash}X l l@{}}
    \toprule
    Project & Lean & Mathlib \\
    \midrule
    Carleson's theorem on Fourier series
      \cite{becker2025blueprintformalizationcarlesonstheorem}
      & {\scriptsize\texttt{v4.33.0-rc1}} & {\scriptsize\texttt{c7e4bc625ece}} \\
    Brownian motion and stochastic integrals
      \cite{degenne2025formalization}
      & {\scriptsize\texttt{v4.31.0}} & {\scriptsize\texttt{fabf563a7c95}} \\
    Smooth ergodic theory \cite{erdogictheory}
      & {\scriptsize\texttt{v4.30.0-rc2}} & {\scriptsize\texttt{34f7a6cd150f}} \\
    Polynomial Freiman--Ruzsa conjecture
      \cite{dilliesformalization}
      & {\scriptsize\texttt{v4.33.0-rc1}} & {\scriptsize\texttt{38b74e6b6295}} \\
    Fermat's Last Theorem \cite{buzzardformalization}
      & {\scriptsize\texttt{v4.32.0}} & {\scriptsize\texttt{81a5d257c8e4}} \\
    $h$-principle and sphere eversions
      \cite{vandoornformalization2023}
      & {\scriptsize\texttt{v4.32.0-rc1}} & {\scriptsize\texttt{e752928d1223}} \\
    \bottomrule
  \end{tabularx}
\end{table}

\begin{table}[H]
    \centering
    \caption{Per-project precision and recall underlying the pooled metrics of Table~\ref{tab:loocvperformance}; both LLM columns use Claude Opus 5.5.}
    \label{tab:perfold}
    \begin{tabular}{lcccccc}
    \toprule
    & \multicolumn{2}{c}{Deterministic} & \multicolumn{2}{c}{LLM Judge} & \multicolumn{2}{c}{Hybrid}\\
    Project & P & R & P & R & P & R\\
    \midrule
    Brownian motion    & 0.667 & 0.804 & 0.661 & 0.899 & 0.810 & 0.866\\
    Carleson           & 0.619 & 0.622 & 0.856 & 0.697 & 0.838 & 0.651\\
    ErgodicTheory      & 0.809 & 0.856 & 0.751 & 0.917 & 0.842 & 0.870\\
    Fermat's Last Thm. & 0.473 & 0.914 & 0.559 & 0.907 & 0.798 & 0.861\\
    PFR                & 0.799 & 0.609 & 0.863 & 0.867 & 0.914 & 0.641\\
    Sphere eversion    & 0.591 & 0.679 & 0.509 & 0.728 & 0.803 & 0.704\\
    \bottomrule
    \end{tabular}
\end{table}

\begin{table}[H]
    \centering
    \caption{Per-project true positive, false positive and false negative counts underlying Table~\ref{tab:perfold}.}
    \label{tab:perfold-counts}
    \begin{tabular}{lccc}
    \toprule
    Project & Deterministic & LLM Judge & Hybrid\\
    \midrule
    Brownian motion    & 222/111/54 & 248/127/28 & 239/56/37\\
    Carleson           & 148/91/90  & 166/28/72  & 155/30/83\\
    ErgodicTheory      & 587/139/99 & 629/209/57 & 597/112/89\\
    Fermat's Last Thm. & 138/154/13 & 137/108/14 & 130/33/21\\
    PFR                & 151/38/97  & 215/34/33  & 159/15/89\\
    Sphere eversion    & 55/38/26   & 59/57/22   & 57/14/24\\
    \bottomrule
    \end{tabular}
\end{table}

Table~\ref{tab:perfold} reports the per-project precision and recall underlying the pooled metrics of Table~\ref{tab:loocvperformance}, and Table~\ref{tab:perfold-counts} the counts (TP/FP/FN) they are computed from.
For the three methods admitting a pooled tp/fp/fn decomposition (the cosine-threshold baseline is omitted; see main text). LLM Judge recall is computed over all reference edges, including ones never surfaced among the top-10 cosine candidates.

\section{Autoformalization Edges}
\label{app:autoform-edges}
\begin{figure}[!ht]
    \centering
    \includegraphics[width=\columnwidth]{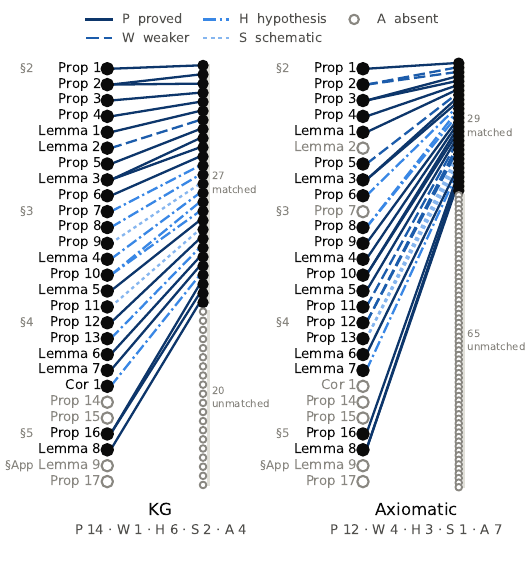}
    \caption{NL--FL bipartite graphs of the two formalizations of Luo \& Bertozzi (2017). In each panel the left column holds the paper's 27 numbered results and the right column the run's own Lean declarations. Each edge is graded: P, proved in the paper's setting; W, a weaker or different statement; H, a key step of the proof taken as a hypothesis; S, a schematic shell whose conclusion or whole proof sits in the hypotheses. Hollow nodes are results with no declaration (left) and declarations that formalize no numbered result (right).}
    \label{fig:autoform-bipartite}
\end{figure}

Figure~\ref{fig:autoform-bipartite} draws the edges behind Table~\ref{tab:autoform}.

\end{document}